\documentclass[sigconf]{acmart}
\AtBeginDocument{%
  }

\copyrightyear{2027}
\acmYear{2027}
\setcopyright{cc}
\setcctype{by}
\acmConference[HRI '27]{Proceedings of the 2027 ACM/IEEE International Conference on Human-Robot Interaction}{March 08--12, 2027}{Santa Clara, CA, USA}
\acmBooktitle{Proceedings of the 2027 ACM/IEEE International Conference on Human-Robot Interaction (HRI '27), March 08--12, 2027, Santa Clara, CA, USA}
\acmDOI{10.1145/3833868.3874480}
\acmISBN{979-8-4007-2893-8/2027/03}

\begin{document}

\title{Correct Me (Not): Effect of Robot Motion Predictability on Human Corrections}


\author{Yijun Zhou}
\affiliation{%
  \institution{Vrije Universiteit Amsterdam}
  \city{Amsterdam}
  \country{Netherlands}}
\email{zhouyijun75@gmail.com}

\author{Kim Baraka}
\affiliation{%
  \institution{Vrije Universiteit Amsterdam}
  \city{Amsterdam}
  \country{Netherlands}}
\email{k.baraka@vu.nl}

\renewcommand{\shortauthors}{Yijun Zhou and Kim Baraka}

\begin{abstract}
In Human-Interactive Robot Learning (HIRL), a person supervises a robot and provides feedback it uses to improve. Learning from Correction (LfC) is one such setting, where a common modelling choice treats corrections as feedback on task state and task error. People correct a robot while watching it move, yet how it moves is left unmodeled: if motion affects how a person corrects it, the robot partly determines the supervision it learns from. We study how motion predictability affects corrections, while holding task and goal constant. In a within-subjects user study (\mbox{$N = 32$}), participants supervise $16$ trials across two pick-and-place tasks under high-predictability (\textbf{HP}) and low-predictability (\textbf{LP}) motion, with all trajectories reaching the goal. We find that \textbf{LP} motion leads to more frequent and earlier corrections in both tasks. A thematic analysis of $206$ free-text reasons shows that corrections under \textbf{LP} target the robot's motion itself, whereas those under \textbf{HP} reflect positional adjustment or user preference. We find no detectable difference in correction magnitude or duration across conditions, although corrections under \textbf{LP} begin at a larger task error. Motion predictability therefore changes what a correction means, even when the corrective input appears similar: the robot participates in the loop that produces its own supervision. Predictability is only one motion property, and correction one form of feedback. The same loop opens a broader opportunity for interactive learning systems where humans provide supervision.

\end{abstract}





\maketitle

\section{Introduction}
\label{sec:intro}

\begin{figure}[t]
    \centering
    \includegraphics[
        width=\linewidth,
        alt={Comparison of predictable and unpredictable robot
        motion and human intervention via a VR controller.}
    ]{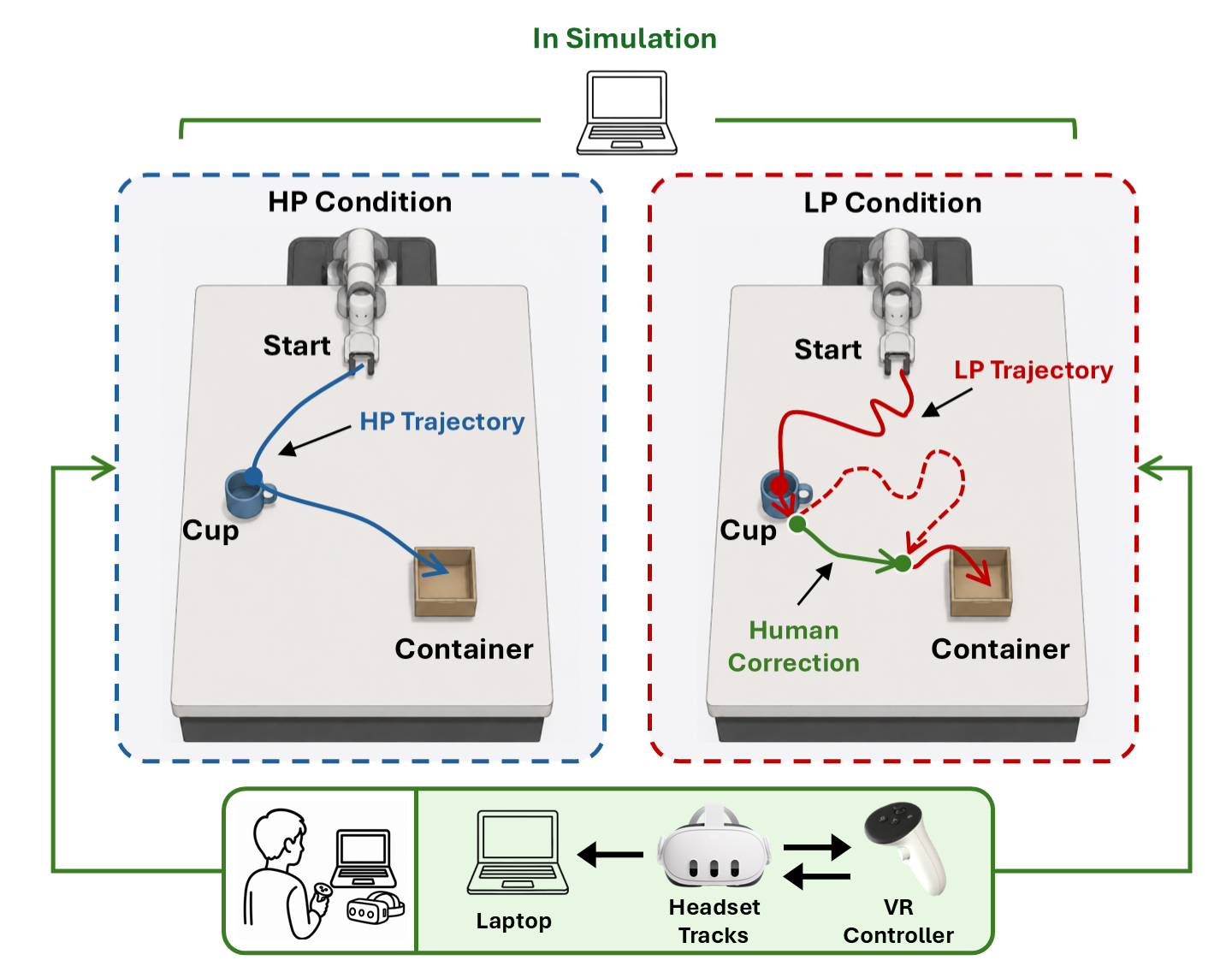}
    
    \Description{Two simulated pick-and-place scenes compare 
    high and low motion predictability. Under HP, a solid blue 
    trajectory connects the start, cup, and container directly. 
    Under LP, an irregular red trajectory is redirected by a 
    green human correction, with the untraveled path shown as 
    a dashed red line. Below, a participant observes the 
    simulation on a laptop and intervenes via a VR controller.}
    
    \caption{Under high predictability (HP), the robot moves directly to the goal (solid blue). Under low predictability (LP), it deviates from the expected path (solid red); the participant intervenes to redirect it (solid green), leaving the rest untraveled (dashed red). Participants see the simulation on a laptop, intervening via a VR controller. The task is illustrative.}
    \label{fig:sec1_overview}
\end{figure}

In Human-Interactive Robot Learning (HIRL), a person supervises a robot as it learns, providing feedback that the robot uses to improve its behavior~\cite{baraka2026human, celemin2022interactive}. This feedback can take the form of demonstrations of desired behavior~\cite{ravichandar2020recent}, evaluative feedback on executed actions~\cite{bradknox-thesis}, or corrections that redirect robot motion~\cite{spencer2020learning}. Of these, corrections stand out as a powerful and tailored feedback type: unlike demonstrations, they happen online and in-context; unlike evaluative feedback, they do not just flag suboptimal behavior but also indicate how to adjust it. Learning from Correction (LfC) uses these corrections as supervision for policy improvement~\cite{10.1177/02783649211050958, bajcsy2018learning, pmlr-v87-losey18a, spencer2020learning}. The premise of this work is that HIRL is inherently a feedback loop~\cite{baraka2026human}, in which robot behavior, including characteristics of robot motion, affects whether and how a person corrects it.

Most existing LfC representations, however, leave the robot's role in the feedback loop unmodeled. Corrections are explained in terms of the task objective, task error, or a preferred state~\cite{9472948, 9372859, pmlr-v78-bajcsy17a, li2021learning}. Each describes where the robot is in the task, rather than \textit{how} it is moving. Consider a robot placing a cup into a container in two different motion styles (Figure~\ref{fig:sec1_overview}, top). In both cases the robot succeeds, but a user may correct in one case and not the other, for example, when it takes an indirect path toward the container. Task outcome alone cannot explain correction decisions. One missing factor is the motion through which that outcome is produced. For example, Wang et al.~\cite{wang2025effects} found that a robot's competency and motion legibility affect how people provide correction feedback. Relatedly, a robot's communication strategy has been shown to influence when people intervene~\cite{10801897}, and the robot's behavior has been described as a continuous input to the decision to intervene~\cite{hilpert2026teaching}. 

Building on these insights, our work zooms in on an unexplored but crucial motion characteristic in the context of LfC, namely \textit{motion predictability}. In most LfC settings, it is assumed that the supervisor knows the intended task goal, since a correction is only interpretable relative to the objective it is meant to improve~\cite{pmlr-v78-bajcsy17a, 10.1177/02783649211050958}. With the goal known, the observer can evaluate how the robot is moving toward it. Such a judgment relies on an expectation of what motion toward that goal should look like. How well the executed motion matches that expectation is what Dragan et al.~\cite{dragan2013legibility} call \textit{predictability}. This defining condition therefore makes predictability precisely relevant to the LfC setting. Another motivating reason for studying predictability in this context comes from safety-related aspects: a person sharing space with a robot makes decisions based on predictions of robot behavior, in the LfC case potentially preventing safety-critical events before they occur. More generally, predictability can thus affect what the correction is responding to, and consequently what that correction means. 

In this paper, we study how robot motion predictability affects the corrective behavior of a supervisor in manipulation tasks. We present a within-subjects user study (\mbox{$N = 32$}) in which participants supervise a simulated robot arm across two pick-and-place tasks that differ in objects and targets, intervening through a VR controller (Figure~\ref{fig:sec1_overview}, bottom). Under high-predictability (\textbf{HP}) motion the robot moves directly toward the goal; under low-predictability (\textbf{LP}) motion it reaches the goal through hesitation or indirect routing. The task, the goal, and the outcome are held constant. The main contributions of this paper are as follows:
\begin{itemize}
    \item We propose a motion-aware framing of human corrections in LfC, explicitly accounting for trajectory-history information beyond instantaneous task state and task error.
    \item We provide empirical support for this framing through a within-subjects user study ($N = 32$), showing that motion predictability changes whether and when people correct a robot, even when all trajectories succeed.
    \item We use self-reports and thematic analysis to characterize why people correct and what their corrections mean under different levels of motion predictability.
\end{itemize}

\section{Background and Related Work}
\label{sec:sec2}

\subsection{Learning from Correction (LfC)}
\label{sec:sec2_lfc_background}

In LfC, a supervisor intervenes in the robot's motion to redirect it toward the desired behavior~\cite{celemin2022interactive, spencer2020learning}. A learning algorithm then compares the original motion with the correction to infer which task features matter, and updates the policy accordingly~\cite{bajcsy2018learning, pmlr-v78-bajcsy17a, pmlr-v87-losey18a}. 

In most LfC settings, the supervisor knows the intended task goal, allowing corrections to be interpreted with respect to the objective they are meant to improve~\cite{pmlr-v78-bajcsy17a, 10.1177/02783649211050958}. LfC can also be extended to settings where the goal must first be inferred from the robot's behavior~\cite{wang2025effects, wang2026enhancing}. We study the more common known-goal setting. Here, correction requires the supervisor to judge whether the current situation is on track for the task. A common modelling choice is then to represent correction as a local modification to a nominal state, trajectory, or action~\cite{9472948, 9372859, pmlr-v78-bajcsy17a, li2021learning, mehta2024unified}. This choice treats correction as feedback conditioned on task state and task error, which we express as:
\begin{equation}
    p(c_t \mid s_t, e_t),
\end{equation}
where $c_t$ denotes the human correction signal or correction decision at time $t$, $s_t$ is task-relevant state at time $t$ (e.g., object pose, robot pose), and $e_t$ is a task-error measure derived from that state relative to a task-relevant reference. Both are instantaneous quantities describing the situation at $t$; $e_t$ depends only on the current state, independently of the path leading to it and of the actions that follow. Judging it does not require the supervisor to know the optimal action sequence that achieves the goal. 

This is convenient for learning, but it leaves out how the robot arrived at that state and how its motion may affect the correction decision. Recent evidence suggests that this effect exists. Hoegerman et al.~\cite{10801897} observed that the robot's communication strategy affected how participants intervened in a shared autonomy setting, suggesting that robot-side behavior affects human correction decisions. Baraka et al.~\cite{baraka2026human} argued that the influence between humans and robots in interactive learning is bidirectional: instructors may need to adapt their teaching methods as the robot's behavior is not stationary. To the best of our knowledge, Wang et al.~\cite{wang2025effects} is the only prior work that has investigated how robot behavior properties (competency, legibility) affect whether and how participants correct a robot. Their study concerns an unknown-goal setting, where legibility is particularly relevant. In the more common known-goal setting, the relevant property is instead motion predictability, which has not been examined as an independent variable in correction.

\subsection{Motion Predictability and Related Factors}
\label{sec:sec2_predictability}
\begin{figure}[t]
    \centering
    \includegraphics[
        width=\linewidth,
        alt={Four trajectory diagrams contrasting motion
        predictability and legibility under known and unknown
        goals.}
    ]{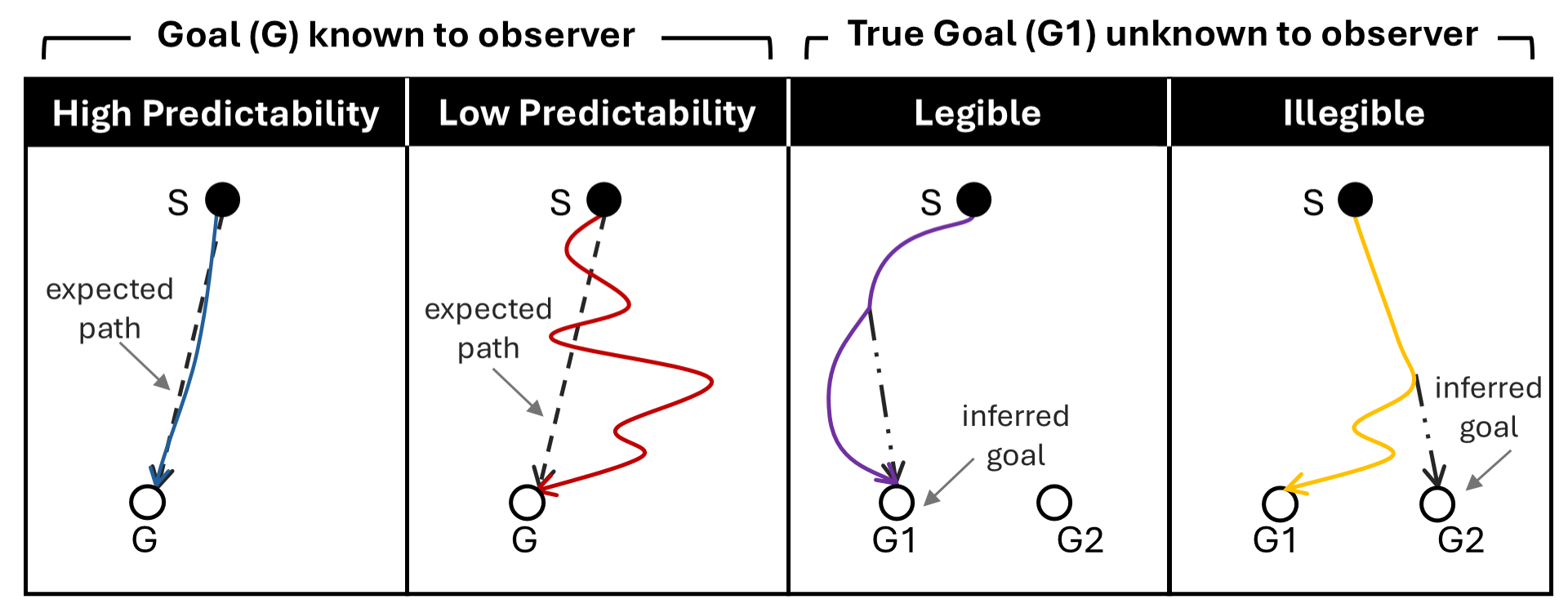}
    
    \Description{Four panels compare high predictability, low 
    predictability, legible motion, and illegible motion. With 
    a known goal G, predictable motion follows the expected 
    path, whereas low-predictability motion deviates from it. 
    With an unknown goal, legible motion reveals G1 early, 
    whereas illegible motion initially suggests G2 before 
    reaching G1.}
    \caption{Comparison of predictability (left) and legibility (right). With a known goal \(G\), predictable motion follows the expected path, while low-predictability motion deviates from it. With an unknown goal, legible motion reveals \(G1\) early, while illegible motion initially suggests \(G2\). Dashed gray lines indicate the expected path (left) and inferred goal (right). This work focuses exclusively on motion predictability.}

    \label{fig:sec2_p_l}
\end{figure}

Motion predictability describes how well a trajectory matches the expectations of an observer given a known goal~\cite{dragan2013legibility}. In experimental settings, high-predictability trajectories are commonly represented as the most efficient paths~\cite{wang2025effects,Dragan-RSS-13}. However, predictability is \textit{not} equivalent to path efficiency. Predictability describes the match between a trajectory and an observer's expectations, while path efficiency is a common way to express it. The same trajectory can appear more or less predictable depending on the task setup and the observer's prior knowledge.

By contrast, legibility asks whether the observer can infer an unknown goal from the robot's early motion~\cite{dragan2013legibility,Dragan-RSS-13} (Figure~\ref{fig:sec2_p_l}). To convey its intent quickly, a legible robot may deviate from the shortest path and exaggerate its motion toward the intended goal. This makes the two properties fundamentally different: optimizing one often comes at the cost of the other. For example, consider a robot reaching for cup A where cup B is also on the table. A legible trajectory may curve away from B, so that an uninformed observer would quickly infer that A is the goal. Yet to an observer who already knows the goal is A, this same curve may appear unnecessary and unexpected, making the trajectory less predictable.

Competency captures a third factor. While predictability and legibility concern how a particular motion is interpreted in relation to a task goal, competency reflects the observer's perception of the robot's overall ability based on its past performance~\cite{fong2001collaborative, cantucci2026role}.

Wang et al.~\cite{wang2025effects} studied how competency and legibility affect correction feedback. They treated predictable motion as the baseline level of legibility, defined as the short, efficient output of a planner. However, as their participants did not know the robot's goal in advance, this baseline does not fully match the formal definition of predictability. To our knowledge, prior LfC works have not directly examined motion predictability as an independent variable. Our study addresses this gap.

\section{Research Questions and Hypotheses}
\label{sec:rq}

Existing LfC work commonly models correction as feedback conditioned on task state and task error (Section~\ref{sec:sec2_lfc_background}). However, growing evidence indicates that properties of the robot's motion also influence correction decisions~\cite{wang2025effects, 10801897}. If correction behavior cannot be fully captured by the current representation, then a more complete framing should make the role of robot motion explicit:

\begin{equation}
    p(c_t \mid s_t, e_t, m_{0:t}).
\end{equation}
Here $m_{0:t}$ denotes any trajectory-history feature not captured by the instantaneous $(s_t, e_t)$. We define $s_t$ in terms of task-relevant poses, excluding velocities, and $e_t$ as a task-error measure derived from that state. Unlike these instantaneous quantities, $m_{0:t}$ captures motion over a time interval, including velocity, direction of motion, and path history. The same $(s_t, e_t)$ can therefore be reached by motions that differ in $m_{0:t}$. Whether accounting for such motion-related information is necessary beyond the instantaneous representation is an empirical question. Our study investigates this question without assuming a particular functional form for $m_{0:t}$.

To test this extended framing, we ask:

\vspace{0.1cm}
\noindent\textbf{Main RQ:}
\textit{Does motion predictability affect human correction behavior?}
\vspace{0.1cm}

However, human correction behavior involves several distinct aspects. We therefore decompose the main question into three sub-questions: whether and when corrections happen (\textbf{RQ1}), why participants believe they corrected (\textbf{RQ2}), and how much corrective input they provide (\textbf{RQ3}).

%===RQ1
\subsection{Occurrence and Timing for Correction (RQ1)}

%\textbf{RQ1} asks whether predictability affects correction occurrence and timing. If it does not, then predictability can be safely ignored in LfC, and the subsequent questions become unnecessary. Thus we ask:

\vspace{0.1cm}
\textit{RQ1: Does predictability affect whether and when people intervene?}
\vspace{0.1cm}

If correction depends only on whether the robot reaches the goal, predictability should not affect whether or when people intervene. But if motion that is hard to anticipate lowers confidence in the robot's future behavior, \textbf{LP} motion may cause earlier and more frequent intervention. We therefore expect:

\textbf{H1A:} Participants in the \textbf{LP} condition will correct the robot more frequently than in the \textbf{HP} condition.

\textbf{H1B:} Participants in the \textbf{LP} condition will intervene earlier in the trajectory than in the \textbf{HP} condition.

%===RQ2

\subsection{Perceived Reasons for Correction (RQ2)}

%\textbf{RQ1} asks whether motion predictability affects when and how often people intervene. \textbf{RQ2} shifts the focus to \textit{why} they intervene: whether different predictability conditions lead participants to interpret their corrections differently. 

\vspace{0.1cm}
\textit{RQ2: Does motion predictability affect the perceived reason for human correction?}
\vspace{0.1cm}

When the robot motion matches expectation (\textbf{HP}), the motion itself is unlikely to cause correction. If participants still choose to intervene, their corrections are more likely driven by the robot's position relative to the goal. When robot motion deviates from expectation (\textbf{LP}), the motion itself may become a reason for correction, even if the robot might still complete the task successfully. We therefore expect:

\textbf{H2A:} In the \textbf{HP} condition, participants will more often describe their corrections as responses to perceived task failure.

\textbf{H2B:} In the \textbf{LP} condition, participants will more often describe their corrections as responses to robot motion behavior.

%===RQ3
\subsection{Amount of Corrective Input (RQ3)}

%\textbf{RQ1} and \textbf{RQ2} address when corrections happen and why participants believe they occur. \textbf{RQ3} examines the extent of these corrections, asking:

\vspace{0.1cm}
\textit{RQ3 (exploratory): Does predictability affect the amount of corrective input?}
\vspace{0.1cm}

Beyond \textit{whether} and \textit{why} people correct, the \textit{amount} of corrective input may also depend on predictability. However, correction magnitude and duration could change in either direction: \textbf{LP} motion may demand larger corrections to redirect the robot, but may also trigger earlier interventions that occur before larger task error accumulates. 

Due to the lack of previous evidence, we treat \textbf{RQ3} as exploratory. No hypotheses are specified. 

\section{Methodology}

\subsection{Participants}

We recruited $32$ participants ($15$ male, $14$ female, $2$ non-binary, $1$ preferred not to say; median age $= 22$, range $18$--$30$) at our university campus voluntarily. The sample size ($N = 32$) was chosen to assign $4$ participants to each of the $8$ counterbalanced task/trial orders. A sensitivity analysis indicated $80\%$ power at $\alpha = 0.05$ to detect a standardized paired effect of $d_z \geq 0.51$.

Familiarity and experience were assessed using two $7$-point items: ``How familiar are you with robots?'' and ``How much prior experience do you have with VR controllers?'' 

Self-reported robot familiarity was moderate (median $= 4$ out of $7$, $SD = 1.5$), and VR controller experience was low to moderate (median $= 3$ out of $7$, $SD = 1.6$). The study was conducted according to institutional ethics guidelines, and all participants provided informed consent before participation.

\subsection{Tasks}
\label{sec:task}
\begin{figure}[t]
    \centering
    \includegraphics[
        width=0.8\linewidth,
        alt={Two simulated pick-and-place tasks illustrated
        across grasp, transport, and insert phases.}
    ]{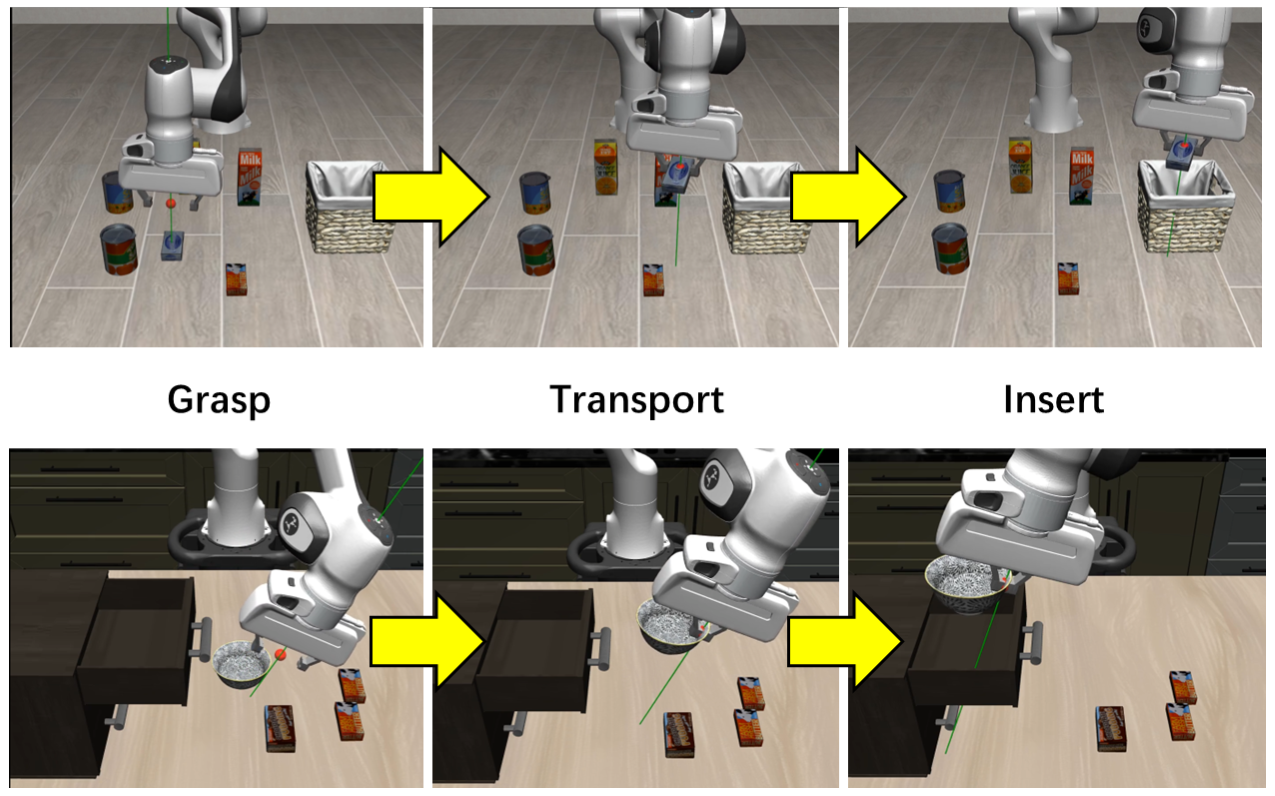}
    
    \Description{Two rows of simulation screenshots show three 
    phases of each task: grasp, transport, and insert. In Task A, 
    the robot picks up a cream cheese and places it into a 
    basket. In Task B, the robot picks up a bowl and places it 
    into a top drawer. Yellow arrows indicate progression 
    between phases.}
    \caption{Tasks used in the main study: Task~A (top) and Task~B (bottom).}
    \label{fig:sec4_2tasks}
\end{figure}

We used two pick-and-place tasks to test whether the effect of predictability generalizes across tasks. Both tasks share the same three-phase setup (\textit{grasp}, \textit{transport}, \textit{insert}), but differ in objects and targets (Figure~\ref{fig:sec4_2tasks}). 

In \textbf{Task~A}, the goal is to pick up a cream cheese and place it into a basket. In \textbf{Task~B}, the goal is to pick up a bowl and place it into a top drawer.

\subsection{Simulation and Control Interface}

We conducted the study in a simulation built on the LIBERO benchmark~\cite{liu2023libero}, which uses a 7-DoF Franka Emika Panda arm. In each trial, the robot executed one of the pre-recorded trajectories from the validated set (see Section~\ref{sec:traj} for recording and classification).

Participants intervened using an Oculus Quest~3 VR controller with an open-source teleoperation interface~\cite{10.1145/3776734.3794405}, with button-controlled 6-DoF end-effector commands.

After each correction, the robot returned to the nearest waypoint on its pre-recorded trajectory and resumed execution. Although human corrections often unfold as multi-step sequences~\cite{li2021learning}, we recorded the total number of corrections per trial but focused all subsequent analyses on the first correction, as later corrections may be influenced by earlier interventions~\cite{mozer2007sequential}.

\subsection{Experimental Design}

We designed this study to investigate the effect of motion predictability on human correction behavior. We used a within-subjects design with motion predictability as the independent variable (\textbf{HP}, \textbf{LP}). Each participant completed two tasks of eight trials each. Trajectories were hand-designed and validated by an independent rating pilot. Task order and within-task trial order were counterbalanced across participants.

\subsubsection{Design and Controls}
\label{sec:design}
All trials were designed to succeed in the task. The initial design included equal numbers of success and failure trials within each condition. However, pilot testing revealed that failure trajectories were rated as unpredictable regardless of the intended condition: predictability is defined relative to a known goal, and our goal was a completion state, so a trajectory that does not reach it receives a low rating independently of how it moved. We therefore retained only success trajectories, which still varied widely in perceived predictability (Section~\ref{sec:traj}), so that differences in correction behavior could be attributed to predictability rather than to task outcome.

\subsubsection{Independent Variable: Motion Predictability}
\label{sec:pred}

\textbf{HP} trajectories approximated direct, goal-oriented motion through the three task phases. \textbf{LP} trajectories deviated from these expected paths through visible hesitation or indirect routing. To keep the comparison focused on predictability, we designed
the manipulation within a common task structure: the same three task phases (\textit{grasp}, \textit{transport}, \textit{insert}) were preserved under both conditions.

Within this structure, the \textbf{LP} manipulation was applied primarily during \textit{transport}, where the robot moves toward the task goal and deviations from the expected path are most apparent. During \textit{grasp} the robot moves toward the object, which is an intermediate step; during \textit{insert} the remaining motion consists mainly of small positional adjustments near the goal. Varying these phases would introduce properties other than predictability, such as sub-goal approach or placement precision. The composition of the resulting trajectory set is reported in Section~\ref{sec:traj}.

\subsubsection{Trajectory Set and Manipulation Validation}
\label{sec:traj}
Following~\cite{Dragan-RSS-13}, we constructed the trajectory set in two steps: manual trajectory design followed by an independent rating study.

The experimenter first teleoperated the robot via the VR controller interface and recorded a pool of candidate trajectories spanning the intended \textbf{HP}--\textbf{LP} range across all three phases for each task. All trajectories were resampled to $800$~frames to control for duration. Matching mean speed instead of duration would have resulted in longer \textbf{LP} trials, confounding correction occurrence and onset with trial duration.

Ten non-expert human raters, recruited on campus and independent from main-study participants, viewed all candidates in randomized order with the task goal provided. They were instructed: ``Please focus on whether you can anticipate how the robot will move, given the known goal.'' They rated each trajectory on a $1$--$7$ Likert scale ($1$: not predictable at all; $7$: very predictable). We retained trajectories with a mean rating $\leq 3$ as \textbf{LP} and $\geq 5$ as \textbf{HP}, excluding those with mean ratings between $3$ and $5$.

From this validated pool, we selected $4$ successful trajectories per condition per task ($16$ total) for the main study. Predictability ratings were as follows: \textbf{Task~A}: \textbf{HP} ($M=5.70$, $SD=1.25$), \textbf{LP} ($M=2.10$, $SD=1.37$); \textbf{Task~B}: \textbf{HP} ($M=5.50$, $SD=0.97$), \textbf{LP} ($M=2.60$, $SD=1.07$). Consistent with the manipulation design (Section~\ref{sec:pred}), \textit{transport} occupied a larger proportion of trajectory frames under \textbf{LP} than \textbf{HP} ($50.0$--$54.5\%$ vs.\ $39.8$--$39.9\%$), with shorter \textit{insert} ($22.1$--$25.4\%$ vs.\ $34.2$--$36.2\%$) and similar \textit{grasp} proportions ($23.4$--$24.6\%$ vs.\ $24.0$--$25.9\%$). \textbf{LP} paths were less direct and therefore longer (\textbf{Task~A}: $1.51$\,m vs.\ $1.16$\,m; \textbf{Task~B}: $1.48$\,m vs.\ $1.10$\,m).

With the frame count fixed, mean end-effector speed was correspondingly higher under \textbf{LP}. Mean/maximum speeds (m/s) were as follows: \textbf{Task~A}: \textbf{HP} ($0.088/0.350$), \textbf{LP} ($0.113/0.723$); \textbf{Task~B}: \textbf{HP} ($0.055/0.290$), \textbf{LP} ($0.074/0.491$). Minimum speed was zero in all trajectories.

\subsection{Procedures}
\label{sec:procedure}
The study did not involve real-time robot learning. Participants were told that the robot would learn from their corrections. In reality, the robot's behavior was fully scripted and did not adapt to participant input within or across trials. 

This framing was intended to ensure that participants believed their corrections mattered. Had participants known the trajectory was fixed, they would have been watching a video instead of supervising a robot, making corrections less informative about deployed LfC settings. The procedure consisted of the following six steps:

\textbf{1) Familiarization Phase:} Participants practiced using the VR controller and intervening in a separate pick-and-place task (placing a frying pan onto the stove), without exposure to the main tasks.

\textbf{2) Task Instruction and Comprehension Check:} Participants were informed of the task goal and three task phases, and completed a multiple-choice comprehension check on both. They could proceed only after answering both correctly. They were instructed that intervention was optional, that not every trial required correction, and that they could intervene at any time during execution.

\textbf{3) Formal Trials:} Participants completed the counterbalanced trials, with a $15$-second break between tasks.

\textbf{4) Post-Correction Survey:} After trials in which they intervened, participants reported the main reason for their intervention in a free-text response.

\textbf{5) Post-Study Questionnaire:} Participants reported their gender, age, familiarity with robots, and prior experience with the VR controller interface.

\textbf{6) Debrief:} Participants were informed that the robot's trajectories were pre-recorded and did not adapt to their input. The study's actual research goal was explained.

\subsection{Measures}
\label{sec:measures}

\textbf{RQ1 (Occurrence and Timing for Correction).} We measured \textit{whether} a correction occurred (\textit{Correction Occurred}; binary), from which we computed \textit{Correction Occurrence Rate} per condition (i.e., the proportion of corrected trials out of each participant's $8$~\textbf{HP} or $8$~\textbf{LP} trials). We also recorded how many distinct correction episodes occurred per trial (\textit{Correction Count}). To capture \textit{when} corrections occurred, we recorded the raw time from trial start to correction onset (\textit{Onset Time}).

\textbf{RQ2 (Perceived Reasons for Correction).} On trials in which participants intervened, they reported the main reason in a free-text response (\textit{Intervention Reason}). Responses were analyzed using inductive thematic analysis~\cite{braun2006using}, where an initial codebook was developed from the data and applied to the full corpus to compare stated reasons across conditions. Inter-coder reliability was assessed by having an independent second coder apply the codebook to a subsample~\cite{o2020intercoder}.

\textbf{RQ3 (Amount of Corrective Input, exploratory).} We measured correction amount using two metrics: the total VR-controller position command over the first correction, in normalized action-space units (\textit{Magnitude}) and its duration (\textit{Duration}). To help interpret these measures, we recorded two additional quantities for each first correction. \textit{Task Error} was defined as the distance from the end-effector to the current phase target (object during \textit{grasp}; goal during \textit{transport} and \textit{insert}), with phase boundaries manually labeled by the experimenter along each recorded trajectory. \textit{Local Error Reduction} was defined as the reduction in \textit{Task Error} from the start to the end of the correction.

\section{Results}
Participants corrected the robot in $225$ of the $512$ trials. Corrections occurred in $63$ of $256$ \textbf{HP} trials (\textbf{Task A}: $30$, \textbf{Task B}: $33$) and in $162$ of $256$ \textbf{LP} trials (\textbf{Task A}: $83$, \textbf{Task B}: $79$).

%Corrections did not occur in every \textbf{LP} trial. Since all trajectories reached the goal, participants may have considered some deviations acceptable. \textbf{LP} motion increased the likelihood of intervention, while participants' judgments also influenced whether they corrected.  

%Each corrected trial yielded one free-text response, giving the 225 responses analyzed in Section~\ref{sec:rq2_results}.

For \textbf{RQ1} and \textbf{RQ3}, we used multivariable regression with Task and predictability level as categorical predictors and standard errors clustered by participant. The binary outcome \textit{Correction Occurred} was modeled with logistic regression and reported as odds ratios (OR); all remaining continuous outcomes except \textit{Onset Time} were modeled with linear regression. \textit{Onset Time} was modeled with discrete-time survival analysis ($0.5$\,s intervals; uncorrected trials right-censored), as analyzing corrected trials alone would condition on the outcome of \textbf{H1A}. This estimates the intervention hazard, i.e., the likelihood of intervening at each moment given that no correction had occurred yet, reported as hazard ratios (HR). Interaction models (task~$\times$~predictability) were fit to test generalization across tasks. 

To account for trajectory-level variability, we additionally fitted models with crossed random effects for participant and trajectory. \textbf{RQ1} is confirmatory ($p < 0.05$); \textbf{RQ3} is exploratory. We report paired effect sizes ($d_z$) for \textbf{RQ1} and regression coefficients standardized by pooled trial-level SDs ($d$) for \textbf{RQ3}, with participant-level percentile bootstrap CIs. All CIs are $95\%$. For \textbf{RQ2}, free-text responses were analyzed using inductive thematic analysis~\cite{braun2006using}.

\begin{figure}[t]
    \centering
    \includegraphics[
        width=0.8\linewidth,
        alt={Three plots showing more frequent and earlier
        human corrections under low motion predictability.}
    ]{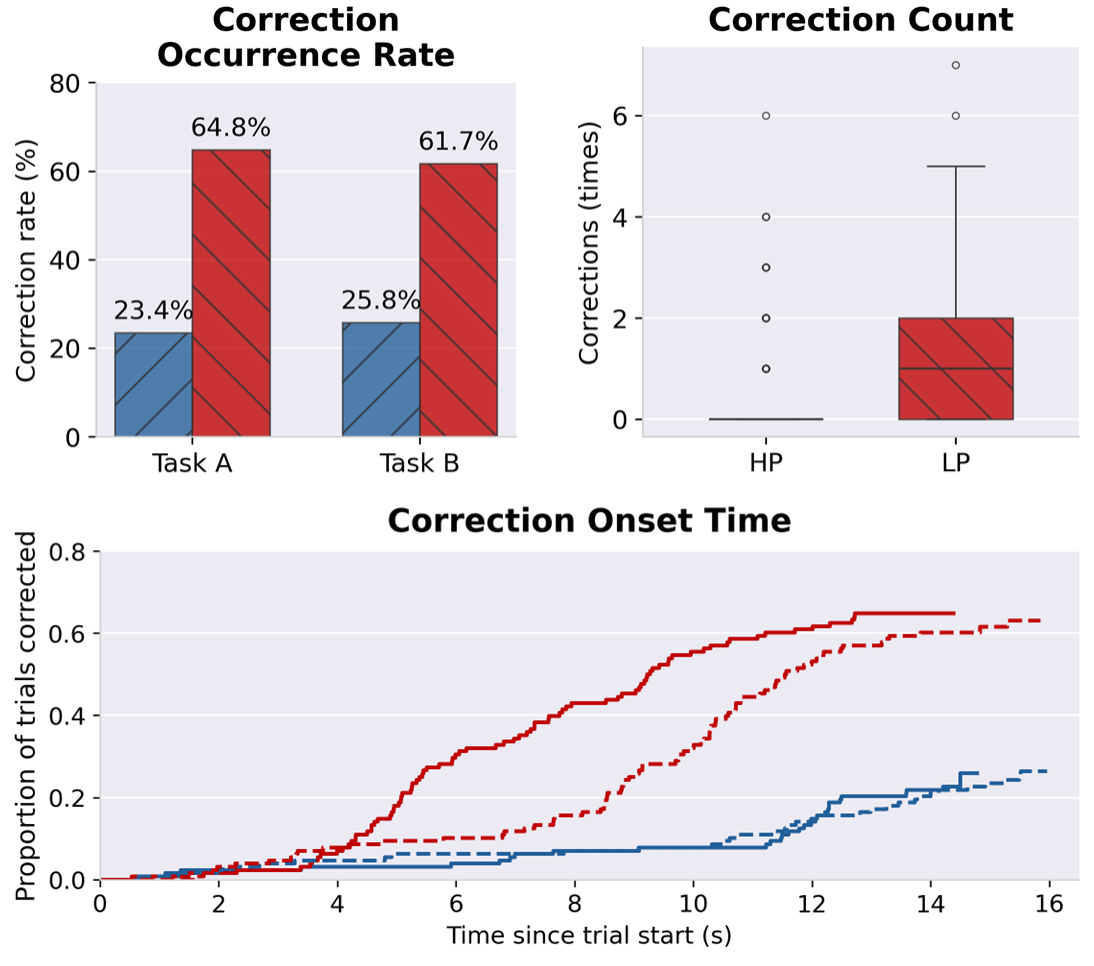}
    
    \Description{A bar chart, boxplots, and cumulative occurrence
    curves compare correction behavior under HP (blue) and LP
    (red). Correction rates are higher under LP in Task A
    (64.8 versus 23.4 percent) and Task B (61.7 versus 25.8
    percent). Correction counts are also higher under LP.
    The cumulative occurrence curves rise earlier and reach
    higher proportions under LP in both tasks. Solid and dashed
    curves represent Tasks A and B, respectively.}
    \caption{\textbf{RQ1} results: correction rate (top left), correction count (top right), cumulative correction occurrence over time (bottom). Blue: HP; red: LP. Solid: Task~A; dashed: Task~B.}
    \label{fig:sec5_rq1_res}
\end{figure}

\subsection{Effects on Occurrence and Timing for Correction (RQ1)}
\label{sec:rq1_results}

\textbf{RQ1} tested whether robot motion predictability affects correction occurrence and timing (Figure~\ref{fig:sec5_rq1_res}).

\textbf{H1A} predicted more frequent corrections under \textbf{LP}. This was supported. \textit{Correction Occurrence Rate} was substantially higher under \textbf{LP} than \textbf{HP} in both tasks (\textbf{Task A}: 64.8\% vs.\ 23.4\%; \textbf{Task B}: 61.7\% vs.\ 25.8\%). A logistic regression on \textit{Correction Occurred} with clustered standard errors confirmed this ($\text{OR} = 5.28$, CI~$[3.07, 9.09]$, $p < 0.001$), with no significant task effect ($p = 0.924$) or task $\times$ predictability interaction ($p = 0.468$). \textit{Correction Count} showed the same pattern, with participants issuing on average $0.82$ more corrections per trial under \textbf{LP} ($\beta = 0.82$, CI~$[0.57, 1.08]$, \mbox{$p < 0.001$}). Both effects were large at the participant level (occurrence rate: $d_z = 1.16$, CI $[0.78, 1.80]$; count: $d_z = 1.14$, CI $[0.79, 1.70]$).

The effect on \textit{Correction Occurrence Rate} was also evident at the participant level (median: \textbf{HP} $= 0.25$, \textbf{LP} $= 0.75$). Of $32$ participants, $24$ corrected more often under \textbf{LP}, $4$ equally often, and $4$ more often under \textbf{HP}; $9$ never corrected under \textbf{HP}.

\textbf{H1B} predicted earlier interventions under \textbf{LP}. This was supported. The hazard model on \textit{Onset Time} showed a higher hazard under \textbf{LP} (HR $= 4.00$, CI $[2.57, 6.20]$, $p < 0.001$), indicating earlier corrections, with no significant task effect ($p = 0.114$) or task~$\times$~predictability interaction (HR $= 0.71$, CI $[0.42, 1.19]$, $p = 0.193$). The effect held in both tasks (\textbf{Task A}: HR $= 4.48$, CI $[2.70, 7.43]$; \textbf{Task B}: HR $= 3.53$, CI $[2.15, 5.80]$; both $p < 0.001$). Median intervention time under \textbf{LP} was $9.2$\,s in \textbf{Task A} and $11.5$\,s in \textbf{Task B}; under \textbf{HP}, it was not reached because fewer than half the trials were corrected.

Although trajectory-level variability was significant for correction occurrence (SD $= 0.63$, $p < 0.001$), predictability effects remained robust under crossed participant and trajectory random effects: occurrence (OR $= 9.21$, CI $[4.23, 20.06]$), count ($\beta = 0.82$, CI $[0.54, 1.09]$), and onset (HR $= 5.65$, CI $[3.30, 9.69]$).

To examine whether speed could explain the observed predictability effects, we added standardized trajectory speed and trial position to the crossed random-effects models. Predictability effects remained significant for occurrence (OR $= 7.41$, CI $[2.52, 21.79]$), count ($\beta = 0.81$, CI $[0.41, 1.21]$), and onset (HR $= 4.57$, CI $[2.17, 9.59]$; all $p < 0.001$). Neither speed ($p = 0.57$, $0.95$, and $0.39$, respectively), trial position, nor its interaction with predictability was significant.

To test whether instantaneous task error could account for the predictability effect, we added time-varying \textit{Task Error} and task phase to the crossed random-effects onset model. Task error predicted intervention (HR $= 1.72$ per $0.1$\,m increase, CI $[1.37, 2.15]$), but the predictability effect persisted (HR $= 5.24$, CI $[2.79, 9.84]$, vs.\ $5.65$ without these covariates; $5.62$ with phase-dependent error effects). Predictability thus provides explanatory information beyond instantaneous task error and phase.

\subsection{Effects on Perceived Reasons for Correction (RQ2)}
\label{sec:rq2_results}

\textbf{RQ2} tested whether motion predictability affects the perceived reasons for human correction. Of the $225$ free-text intervention reasons collected, $19$ were non-informative and excluded (\textbf{HP}: $9$; \textbf{LP}: $10$). The remaining $206$ responses were analyzed using inductive thematic analysis, producing three primary themes (Table~\ref{tab:rq2_themes}). Responses could receive more than one code. Inter-coder reliability was assessed using an independent second coder.

\begin{enumerate}
    \item[A.] \textit{Task-Spatial Judgment}: corrections where participants evaluated the robot's position relative to the task goal.
    \item[B.] \textit{Movement-Quality Judgment}: corrections where participants reacted to the robot's motion itself.
    \item[C.] \textit{Speed and Control Preference}: corrections driven by the participant's own preference for speed or control.
\end{enumerate}

\begin{table}[t]
\centering
\caption{Primary themes and sub-themes from the thematic analysis of intervention reasons ($N_{\text{coded}} = 206$). Percentages are within condition (\textbf{LP}: $152$ responses; \textbf{HP}: $54$ responses). Counts are not mutually exclusive because a response could receive multiple codes.}
\label{tab:rq2_themes}
\small
\setlength{\tabcolsep}{3pt}
\begin{tabular}{@{}lrrr@{}}
\toprule
Theme / Sub-theme & $N$ & LP (\%) & HP (\%) \\
\midrule
\textbf{A. Task-Spatial Judgment} & \textbf{130} & \textbf{96 (63\%)} & \textbf{34 (63\%)} \\
\quad Perceived direction error & 77 & 68 (45\%) & 9 (17\%) \\
\quad Fine spatial misalignment & 57 & 32 (21\%) & 25 (46\%) \\
\quad Placement-mode mismatch & 6 & 1 (1\%) & 5 (9\%) \\
\midrule
\textbf{B. Movement-Quality Judgment} & \textbf{58} & \textbf{54 (36\%)} & \textbf{4 (7\%)} \\
\quad Abnormal orientation & 38 & 36 (24\%) & 2 (4\%) \\
\quad Unnecessary movement & 15 & 14 (9\%) & 1 (2\%) \\
\quad Unpredictable movement & 12 & 11 (7\%) & 1 (2\%) \\
\midrule
\textbf{C. Speed and Control Preference} & \textbf{51} & \textbf{31 (20\%)} & \textbf{20 (37\%)} \\
\quad Slow or hesitant execution & 51 & 31 (20\%) & 20 (37\%) \\
\quad User-initiated takeover & 4 & 1 (1\%) & 3 (6\%) \\
\bottomrule
\end{tabular}
\end{table}

\subsubsection*{Theme A: Task-Spatial Judgment}
\label{sec:theme_a}

\textbf{H2A} predicted that \textbf{HP} corrections would more often be described as responses to perceived task failure. The theme most relevant to this hypothesis in our analysis is \textit{Task-Spatial Judgment}, which captures corrections where participants evaluated the robot's position relative to the task goal. This theme appeared at nearly identical rates across conditions ($63\%$ in both conditions, rounded). At the level of this broad theme, the descriptive results do not support~\textbf{H2A}.

However, the sub-themes showed a different pattern. \textit{Fine spatial misalignment} was more frequent under \textbf{HP} ($46\%$ vs.\ $21\%$ in \textbf{LP}), while \textit{Perceived direction error} was more frequent under \textbf{LP} ($45\%$ vs.\ $17\%$ in \textbf{HP}):

\begin{quote}
    ``the arm was in good position but just outside of basket, so i had to adjust it slightly'' (\textbf{P31, Task~A, HP})
\end{quote}
\begin{quote}
    ``the robot arm seemed going away from the basket'' (\textbf{P15, Task~A, LP})
\end{quote}

\subsubsection*{Theme B: Movement-Quality Judgment}
 
\textbf{H2B} predicted that \textbf{LP} corrections would more often be described as responses to robot motion behavior. This was supported. \textit{Movement-Quality judgment} appeared almost exclusively under \textbf{LP} ($36\%$ of \textbf{LP}; $7\%$ of \textbf{HP}; Table~\ref{tab:rq2_themes}). Participants described the robot's motion as oddly oriented, unnecessarily indirect, or difficult to interpret:

\begin{quote}
    ``The robot arm seemed to be going at an angle that looked incorrect'' (\textbf{P01, Task~A, LP})
\end{quote}
 
\begin{quote}
    ``(The robot arm) took a weird path'' (\textbf{P23, Task~B, LP})
\end{quote}

\subsubsection*{Theme C: Speed and Control Preference}
\label{sec:rq2_theme_C}

This theme was proportionally more common in \textbf{HP} ($37\%$ of \textbf{HP}; $20\%$ of \textbf{LP}; Table~\ref{tab:rq2_themes}). All $51$ responses described the robot as too slow or hesitant, and four of these further expressed a desire to take over control. Mean end-effector speed was lower under \textbf{HP} (Section~\ref{sec:traj}), so these responses may reflect actual pace differences.
 
\begin{quote}
    ``the arm could have moved faster from the cream cheese to the basket'' (\textbf{P07, Task~A, HP})
\end{quote}

Intervention was presented as optional (Section~\ref{sec:procedure}), and $75\%$ of \textbf{HP} trials went uncorrected. Reported reasons may nonetheless not fully reflect what prompted participants to intervene. This applies particularly to this theme, which remains available as a reason when the motion itself gives little to correct.

\subsubsection*{Inter-Coder Reliability}

A second coder, independent of the study design and blind to condition, applied the codebook without access to the first coder's labels. The reliability set included $25\%$ of each sub-theme, plus all remaining instances of the two rarest sub-themes (\textit{Placement-mode mismatch}, $n=6$; \textit{User-initiated takeover}, $n=4$), for which $25\%$ would have been too small to estimate agreement. After deduplication, the set contained $54$ double-coded responses.

Pooling all coding decisions across sub-themes, the two coders agreed on $95\%$ of the $432$ binary coding decisions, against $76\%$ expected by chance, giving Cohen's $\kappa = 0.79$~\cite{cohen1960coefficient}. Because a response could receive multiple codes, we additionally report $\kappa$ per code, as recommended for multi-label coding schemes~\cite{o2020intercoder}. Per-code $\kappa$ ranged from $0.63$ to $0.95$ (median $0.73$; agreement $0.89$--$0.98$). The lowest value was for \textit{Placement-mode mismatch} ($\kappa = 0.63$), where the small count makes the estimate unstable ($95\%$ CI $[0.28, 0.98]$; agreement $0.93$)~\cite{sim2005kappa}. Overall, coding was reasonably consistent between the two coders.

\subsection{Effects on Amount of Corrective Input (RQ3)}
\label{sec:rq3_results}

\begin{figure}[t]
    \centering
    \includegraphics[
        width=0.8\linewidth,
        alt={Four boxplot comparisons showing higher task error
        at correction onset under LP, with overlapping
        distributions for the other correction measures.}
    ]{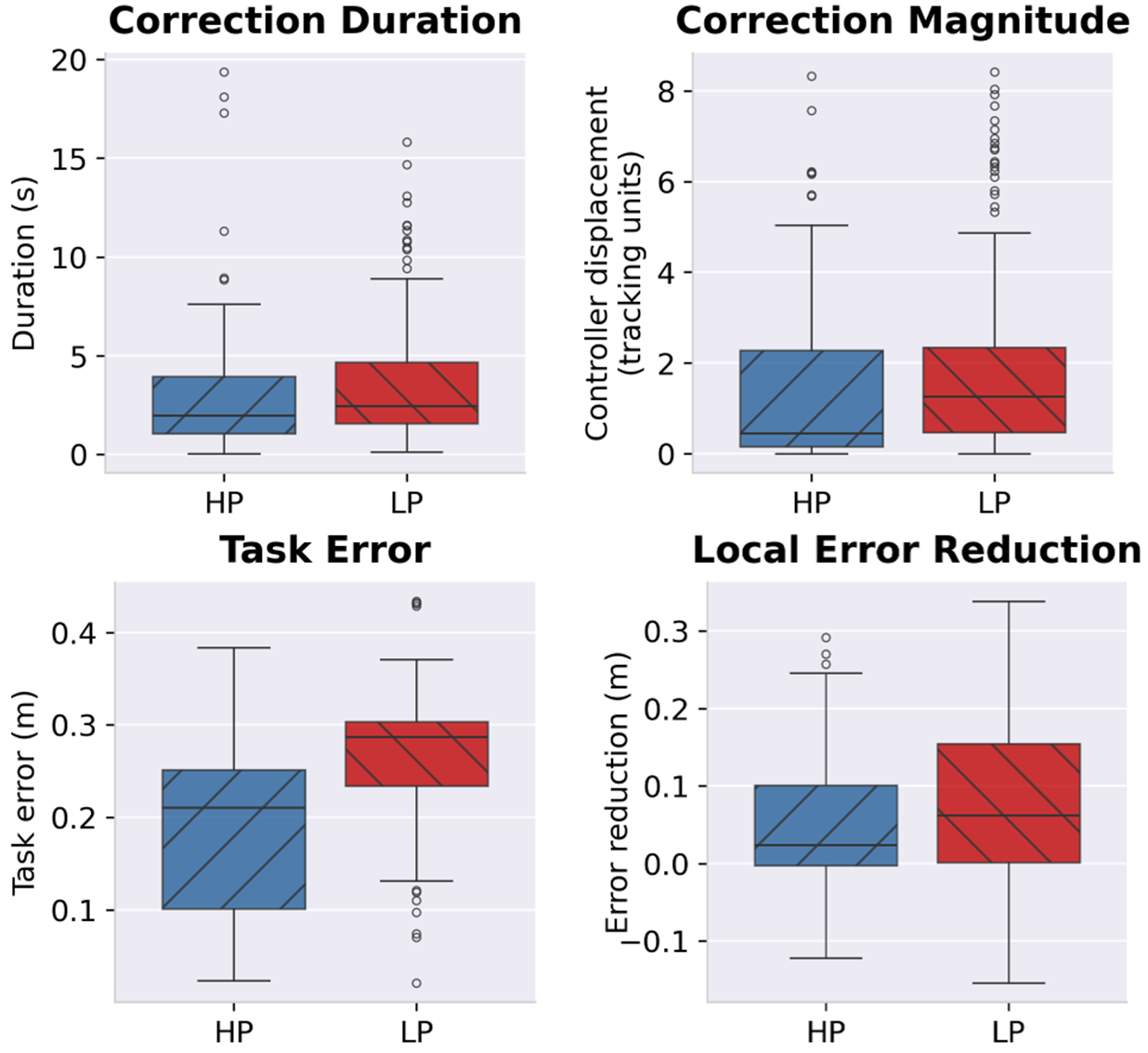}
    
    \Description{Four pairs of boxplots compare correction
    duration, correction magnitude, task error, and local
    error reduction under HP (blue) and LP (red).
    Task error at correction onset is noticeably higher
    under LP. Correction duration, magnitude, and local
    error reduction show substantial overlap between
    conditions.}
    \caption{Results for RQ3 (Amount of Corrective Input).}
    \label{fig:sec5_rq3_res}
\end{figure}

\textbf{RQ3} explored whether predictability affects the amount of corrective input. Unlike \textit{Onset Time}, these measures are only defined once a correction has occurred, so all comparisons here are conditional on intervening. We found no detectable difference in the amount of corrective input across conditions, but corrections began at different levels of task error~(Figure~\ref{fig:sec5_rq3_res}).

Under \textbf{LP}, participants applied on average $0.32$ more units of position command (CI $[-0.46, 1.10]$; $d = 0.15$, CI $[-0.18, 0.57]$) and corrections lasted $0.20$\,s longer (CI $[-1.26, 1.65]$; $d = 0.06$, CI $[-0.28, 0.61]$).

However, \textit{Task Error} at correction onset did differ. Under \textbf{LP}, \textit{Task Error} at first correction was $0.076$\,m higher (CI $[0.049, 0.103]$; $d = 1.00$, CI $[0.63, 1.44]$; \textbf{HP} mean $= 0.19$\,m, \textbf{LP} mean $= 0.27$\,m), meaning the end-effector was farther from the current phase target when participants first intervened. Despite this difference, we found no detectable difference in \textit{Local Error Reduction} ($0.029$\,m higher under \textbf{LP}; CI $[-0.007, 0.064]$; $d = 0.29$, CI $[-0.04, 0.68]$). These conclusions were robust to crossed random effects.

\balance
\section{Discussion}
\label{sec:discussion}

\subsection{The Loop Is Real: Robot Motion Matters for LfC}
\label{sec:motion_matters}

Our introduction described the robot's role in a feedback loop that LfC leaves unmodeled: robot motion affects the corrections from which the robot learns. Our results provide empirical evidence for this link: one property of robot motion---predictability---changed how often, when, and why participants corrected the robot, even though all trajectories succeeded.

Both conditions shared the same task, objects, goal locations, phase structure, and outcome, but the different trajectories produced different instantaneous states and task errors ($s_t$, $e_t$). The experimental contrast alone therefore does not isolate the contribution of $m_{0:t}$. Crucially, however, accounting for time-varying task error and task phase did not explain away the effect of motion predictability: the correction hazard remained more than five times higher under \textbf{LP} (\textbf{RQ1}). Complementing this quantitative evidence, \textit{Movement-Quality Judgment} was substantially more frequent under \textbf{LP} (\textbf{RQ2}), indicating that robot motion itself became a perceived reason for correction.

Robot motion is therefore an integral part of the correction loop. This matters in deployment, where imperfect policies and changing environments can produce motion that departs from human expectations~\cite{firoozi2025foundation, 10.1177/0278364920987859}. How motion changes the meaning of corrections is discussed in Section~\ref{sec:meaning}; how to estimate motion-related information online remains an open problem, discussed in Section~\ref{sec:implications}.

\subsection{What Motion Predictability Changes About Corrections}
\label{sec:meaning}

Predictability changes the human's role in supervision. When motion matched expectation, participants tended to wait until placement was nearly complete; when it did not, they intervened while the robot was still moving toward the goal (Section~\ref{sec:rq1_results}). These are two different activities: one checks a result, the other steers a process. With the same task and goal, robot motion influenced which role the supervisor took.

Participants' stated reasons follow the same division. Under \textbf{HP} they referred to small spatial offsets; under \textbf{LP} they referred to the robot heading in the wrong direction (Section~\ref{sec:theme_a}). Predictable motion appears to reduce concern about direction, shifting attention to smaller deviations near the goal. In this sense, \textit{predictability changes what the supervisor attends to}, from whether the robot is going the right way to how precisely it arrives.

None of this is apparent in the correction signal itself. Despite a larger task error at onset under \textbf{LP}, we found no detectable difference in correction magnitude or duration (Section~\ref{sec:rq3_results}). Two corrections of the same size and length, achieving a similar local improvement, may thus express entirely different judgments. Predictability changes what corrections mean; a learner that fails to distinguish these signals may partly learn from the robot's own motion, misinterpreting the supervisor's intended preferences.  

\subsection{Designing for the Loop: Implications for Future LfC Systems}
\label{sec:implications}

%The loop can be addressed at either end. Our findings suggest one direction for each. 

First, a system could interpret corrections in light of the motion that produced them. This requires an online estimate of $m_{0:t}$. Because predictability depends on the observer's expectation, a designer-chosen geometric metric may not capture it. A practical estimator should therefore be grounded in human judgment, as in our manipulation validation. Even a coarse estimate could be useful: when deviation is high, the system could treat incoming corrections with greater caution, or defer updating until the motion returns within expectation. Whether this improves learning remains an empirical question for future work.

Second, a system could keep its motion predictable to make supervision easier to interpret. This does not remove the problem. Under \textbf{HP}, $37\%$ of corrections still expressed speed or control preferences (Section~\ref{sec:rq2_theme_C}), which also extend beyond task alone. Predictable motion may therefore reduce motion-quality corrections, while preference-driven corrections remain, suggesting that $m_{0:t}$ may not be the only factor beyond $s_t$ and $e_t$.

The broader issue from our results, i.e., \textit{a mismatch between robot behavior and human expectation}, extends beyond predictability and LfC~\cite{baraka2026human, richter2024reducing, pmlr-v70-macglashan17a}. Any interactive learning system in which a human supervises a learner faces a version of the same loop.

% \subsection{Pathway Towards Deployment}
\subsection{Closing the Loop on a Physical Platform}
\label{sec:real_robot}

\begin{figure}[t]
    \centering
    \includegraphics[
        width=\linewidth,
        alt={Four photographs demonstrating the record,
        replay, intervene, and rejoin workflow on a physical
        Franka Emika Panda robot.}
    ]{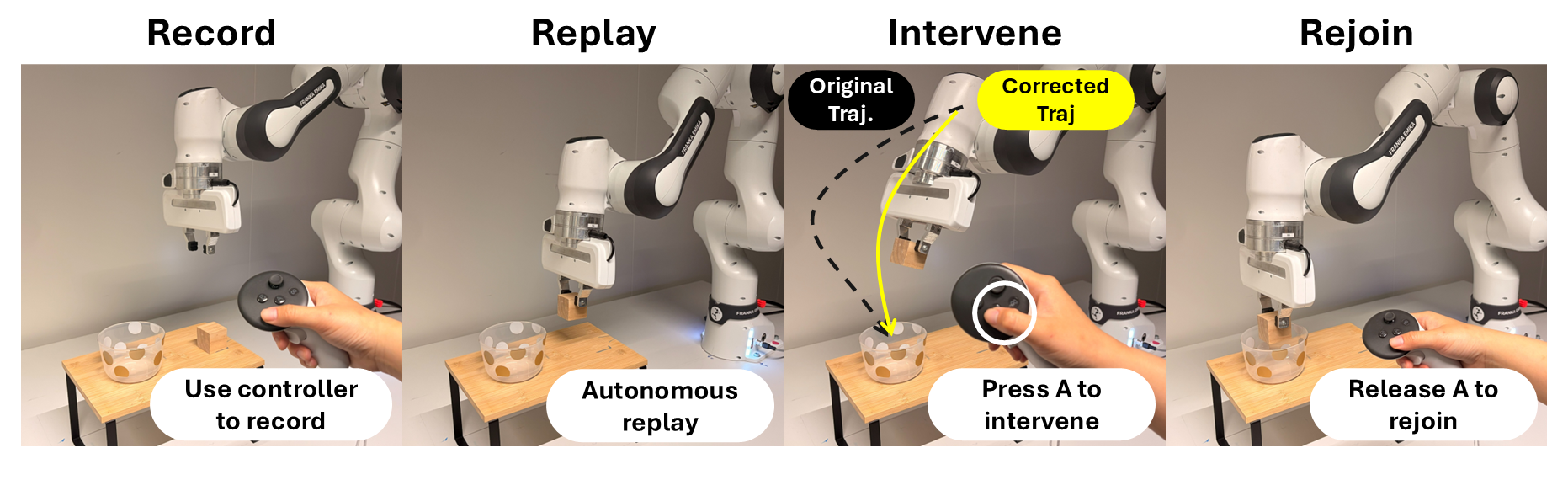}
    
    \Description{Four panels illustrate the physical robot
    workflow. The operator records a reference trajectory
    using a VR controller, and the robot replays it
    autonomously. Pressing the A button enables intervention,
    redirecting the robot from its original trajectory
    (black dashed line) along a corrected trajectory
    (yellow line). Releasing the A button allows the robot
    to rejoin the original trajectory.}
    \caption{Real-robot setup and workflow.} 
    \label{fig:sec6_real_robot_setup}
\end{figure}

To demonstrate feasibility beyond simulation, we implemented the 
record--replay--intervene--rejoin pipeline on a Franka Emika 
Panda~\cite{9721535}. The robot autonomously replays a recorded 
trajectory, accepts interventions through the same VR controller 
mapping, and rejoins the trajectory afterward (Figure~\ref{fig:sec6_real_robot_setup}). We verified the pipeline 
on two tasks: placing a cube into a bowl, and stacking three cups.

Although the prototype replays fixed trajectories and does not update its policy, it provides the physical interaction layer needed for closed-loop LfC and supports future investigation of the questions raised in Section~\ref{sec:implications}. The implementation is publicly available: [\url{https://github.com/ZoExOr/hri2027-predictability-real-robot}].

\subsection{Limitations and Future Work}

Participants were told that the robot would adapt to their corrections, although it did not. Their stated reasons may therefore reflect what they wanted the robot to learn instead of what they judged to be wrong, particularly for \textit{Movement-Quality Judgment} (Section~\ref{sec:rq2_results}), where indirect motion under \textbf{LP} gives participants more to teach. Whether they would still correct successful motion without this belief remains open.

Trajectories were resampled to a fixed frame count to control duration. The longer \textbf{LP} paths therefore had higher mean speed. Although speed was not a significant predictor of any \textbf{RQ1} outcome (Section~\ref{sec:rq1_results}), predictability and speed were not fully isolated.

To avoid drawing attention to predictability, we omitted a main-study manipulation check. Despite independent validation, participants' perceptions of predictability remain unverified. We also did not measure perceived competence, which hesitation and indirect routing under \textbf{LP} may have lowered~\cite{wang2025effects}. Future work should assess both perceptions to disentangle their effects.

The codebook was developed by a single author. Despite independent verification of coding consistency, the organization of codes into themes remains the first coder's interpretation.

Our user study was conducted in simulation. Our real-robot prototype (Section~\ref{sec:real_robot}) demonstrates physical feasibility, but whether the behavioral effects generalize beyond simulation remains untested.

\section{Conclusion}

In this paper, we presented a within-subjects user study (\mbox{$N=32$}) examining how robot motion predictability affects human correction behavior. We found that predictability changes whether and when corrections occur, and what participants perceive as the reason for correcting. Additionally, corrections under \textbf{LP} began at a larger task error, but we found no detectable difference in the amount of corrective input. These differences arose even though every trajectory reached the goal, which supports adding a motion term~$m_{0:t}$ to how corrections are modeled. In practice, this means two corrections of the same size may express different judgments. As robots increasingly learn from human feedback in deployment, they form part of the loop that produces their own supervision, and accounting for how they move becomes part of interpreting what their supervisors mean. These findings offer insights for LfC researchers who interpret corrections as training data and, more broadly, for interactive learning systems in which humans act in a supervisory role.

\begin{acks}
We thank Muhan Hou for his conceptual and technical guidance on the original VR teleoperation interface, Koen Hindriks for manuscript feedback, Lilly Schwarzenbach for hardware support, and the Social AI Lab for its supportive research environment.
\end{acks}

\bibliographystyle{ACM-Reference-Format}
\bibliography{100-references}

\end{document}